\documentclass{applemlr}

\usepackage{amsmath,amsfonts,bm}

\def\eqref#1{equation~\ref{#1}}

\def\1{\bm{1}}

\DeclareMathAlphabet{\mathsfit}{\encodingdefault}{\sfdefault}{m}{sl}
\SetMathAlphabet{\mathsfit}{bold}{\encodingdefault}{\sfdefault}{bx}{n}

\usepackage{url}
\usepackage[table]{xcolor}
\usepackage[dvipsnames]{xcolor}
\usepackage{graphicx}
\usepackage{geometry}
\usepackage{booktabs}
\usepackage[T1]{fontenc}
\usepackage{fontawesome}
\usepackage{fancyhdr}
\usepackage{tocloft}
\usepackage{enumitem}
\usepackage{etoc}
\usepackage{titletoc}
\usepackage{tcolorbox}
\usepackage{listings}
\usepackage{pifont}
\usepackage{pgfplots}
\usepackage{tikz}
\usepackage{subcaption}
\usepackage{amssymb}
\usepackage[rightcaption]{sidecap}
\usepgfplotslibrary{groupplots}
\pgfplotsset{compat=1.18}

\newcommand{\cmark}{\textcolor{green!50!black}{\ding{51}}}
\newcommand{\xmark}{\textcolor{red!80!black}{\ding{55}}}
\definecolor{tickyellow}{HTML}{FFCC00}
\newcommand{\ymark}{\textcolor{tickyellow}{\ding{51}}}
\newcommand\DoToC{%
  \startcontents
  \printcontents{}{1}{\noindent \textbf{\large{Table of Contents}}\vskip3pt\vskip5pt}
  \vskip3pt\vskip5pt
}

\usepackage{color}
\usepackage[dvipsnames]{xcolor}
\definecolor{JalapenoRed}{RGB}{183,21,64}
\definecolor{Belize}{RGB}{41,128,185}
\definecolor{Amour}{RGB}{238,82,83}
\usepackage{colortbl}
\definecolor{directcolor}{RGB}{220,235,255}  
\definecolor{agentcolor}{RGB}{220,245,225}   
\usepackage{hyperref}

\makeatletter
\let\orig@fnsymbol\@fnsymbol
\def\@fnsymbol#1{\ifcase#1\or\relax\else\orig@fnsymbol{#1}\fi}
\makeatother

\title{MI-MMSearch: Multi-Image Vision Centric Benchmark for Multimodal Agentic Search}

\author{
\parbox{\textwidth}{
$^\text{\faApple}$Kartik Narayan\textsuperscript{1},
Tian Cao\textsuperscript{2},
Zhen Yang\textsuperscript{2},
Peng Zhou\textsuperscript{2},
Vishal M. Patel\textsuperscript{1},
Lunbo Xu\textsuperscript{2},
Xiaohui Tao\textsuperscript{2}, Zhe Gan\textsuperscript{2}}
}

\affiliation{\textsuperscript{1}Johns Hopkins University,  \textsuperscript{2}Apple}
\contribution{$^\text{\faApple}$Work done during an internship at Apple.}

\abstract{
    Multimodal large language models (MLLMs) are now capable of leveraging external search tools for visual question answering. However, existing multimodal deep research systems still exhibit shallow multimodal reasoning. Current benchmarks typically rely on a single image, after which retrieval and reasoning proceed largely in the textual domain. Likewise, most data generation pipelines remain text-centric, using images primarily as retrieval cues rather than integral components of reasoning. This setup fails to capture challenges such as cross-image evidence aggregation, visual disambiguation, and reasoning over distributed visual context.
    To quantify these limitations, we introduce MI-MMSearch, a benchmark of 339 questions spanning 1-image, 2-image, and 3-image settings. Our tasks require joint reasoning over interconnected visual and textual evidence distributed across multiple images and external knowledge sources, preventing reliance on single-image or text-only shortcuts. The evaluations of state-of-the-art multimodal search agents on our benchmark reveals significant performance degradation as image cardinality increases, exposing failures in cross-image grounding, planning, and multimodal tool use. These findings highlight the need for deeper integration of visual evidence in future MLLM-based research agents.
}
\date{\sffamily\today}

\begin{document}
\maketitle

\makeatletter
\let\@fnsymbol\orig@fnsymbol
\makeatother
\section{Introduction}
Multimodal large language models (MLLMs) have achieved remarkable progress across a broad range of tasks and are increasingly deployed as general-purpose assistants. However, despite their strong parametric knowledge, these systems remain fundamentally limited by the static nature of their training corpora. As a result, they struggle with knowledge-intensive visual question answering (VQA) tasks that require external information retrieval, multi-hop reasoning, and evidence aggregation across heterogeneous sources.
\begin{figure*}[!t]
    \centering
    \includegraphics[width=\textwidth]{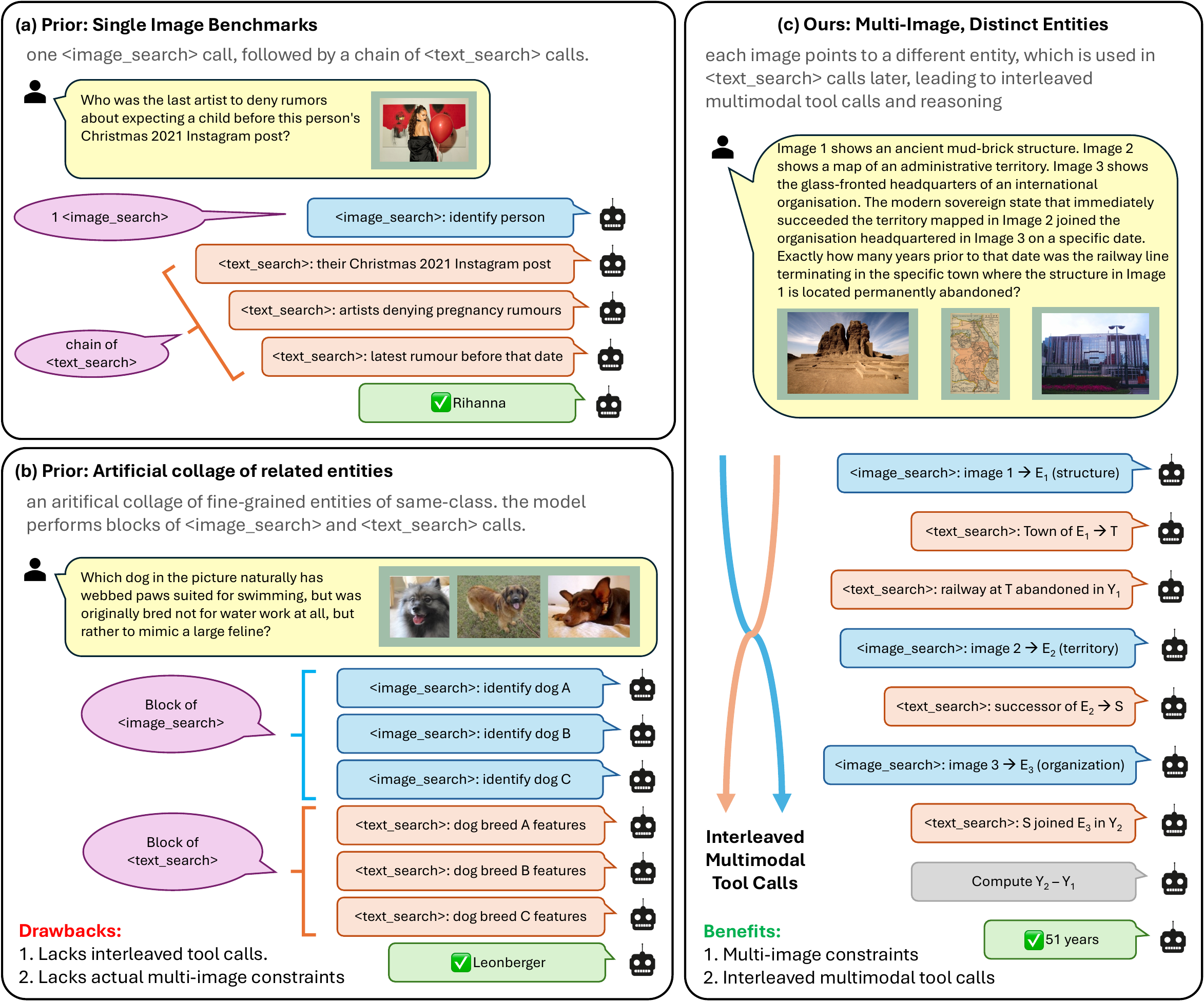}
    \caption{MI-MMSearch addresses two structural limitations of prior multimodal search benchmarks. \\
    (a) \textbf{Shallow Visual Tool Use:} Single-image benchmarks invoke \texttt{<image\_search>} only once to identify the sole visual entity; the remaining trajectory consists of \texttt{<text\_search>} calls, with no further visual tool use. \\
    (b) \textbf{Limited Multi-Image Constraints and Reasoning:} Current multi-image benchmarks combine images of related entities, such as fine-grained instances of the same category (e.g., three dog breeds), into a single, artificially stitched collage. These benchmarks elicit a block of \texttt{<image\_search>} calls followed by a block of \texttt{<text\_search>} calls, but do not enforce joint reasoning across images or require interleaved visual and textual tool use. \\
    (c) \textbf{Our Proposed Benchmark, MI-MMSearch:} MI-MMSearch presents multiple images depicting distinct entities and encourages models to interleave \texttt{<image\_search>} and \texttt{<text\_search>} calls to answer the question. Our benchmark demands joint reasoning across images and cross-image grounding, assessing capabilities that prior benchmarks do not adequately measure.}
    \label{fig:introduction}
\end{figure*}
Recent work~\cite{wu2025mmsearch, narayan2025deepmmsearch, geng2026webwatcher, chen2026opensearch, li2026hypereyes} addresses this limitation by equipping MLLMs with web search and tool-use capabilities, enabling agents that iteratively retrieve evidence and reason over external information. Beyond web-based retrieval,~\cite{ma2026mmtoolsandbox} evaluates visually grounded tool calling in stateful, multi-turn environments, highlighting challenges of visual perception and tool execution. Despite this progress, existing multimodal deep-research frameworks remain fundamentally limited in their ability to retrieve evidence from multiple visual sources, perform multi-image reasoning, establish cross-image grounding, and aggregate distributed evidence across heterogeneous sources.

Existing benchmarks~\cite{wu2025mmsearch, jiang2024mmsearch, chen2023can, mensink2023encyclopedic} predominantly focus on single-image settings, where identifying a salient visual entity is often sufficient for text-based retrieval, reducing subsequent reasoning to the textual domain. More recent benchmarks, such as MMSearch-Plus~\cite{tao2026mmsearch} and MM-BrowseComp~\cite{li2025mm}, include a subset of multi-image questions, but multi-image inputs remain a minority rather than a core task requirement, and are not systematically studied. Moreover, as shown in Table~\ref{tab:benchmark_comparison}, existing benchmarks do not systematically require distinct visual entities to provide complementary constraints that must be jointly resolved. Similarly, existing data generation pipelines either generate search trajectories using text-only systems before attaching images as auxiliary cues~\cite{huang2026vision}, or construct questions around an initial image~\cite{li2026hypereyes, peng2026mta}, limiting visual reasoning to the early stages of the search process. Such designs fail to capture more challenging multimodal behaviors, including cross-image grounding, distributed evidence aggregation, and reasoning over complementary visual contexts. Taken together, these limitations leave genuine multi-image search and reasoning insufficiently explored, with substantial room of improvement in current models.
\begin{table*}[t]
\centering
\small
\setlength{\tabcolsep}{4.8pt}
\renewcommand{\arraystretch}{1.15}

\caption{
Comparison with existing knowledge-intensive VQA, multimodal search, and browsing benchmarks. \textbf{MI-MMSearch} evaluates reasoning over multiple distinct input images, where each image provides a necessary constraint for answering the question. \ymark  means less than $30\%$ samples of the dataset require that capability.
}
\label{tab:benchmark_comparison}

\resizebox{\textwidth}{!}{%
\begin{tabular}{lcccccc}
\toprule
\textbf{Benchmark}
& \textbf{Samples}
& \shortstack{\textbf{Multi-Image}\\\textbf{Input}}
& \shortstack{\textbf{Distinct Image}\\\textbf{Entities}}
& \shortstack{\textbf{Multi-Image}\\\textbf{Constraint}}
& \shortstack{\textbf{Textual}\\\textbf{Multi-hop}}
& \shortstack{\textbf{Interleaved}\\\textbf{Image--Text Search}}
\\
\midrule

InfoSeek~\cite{chen2023can}
& 347,980
& \xmark & \xmark & \xmark & \xmark & \xmark
\\

E-VQA~\cite{mensink2023encyclopedic}
& 5,750
& \xmark & \xmark & \xmark & \xmark & \xmark
\\

FVQA~\cite{wu2025mmsearch}
& 1,800
& \xmark & \xmark & \xmark & \xmark & \xmark
\\

MMSearch~\cite{jiang2024mmsearch}
& 300
& \xmark & \xmark & \xmark & \cmark & \xmark
\\

DynVQA~\cite{li2024benchmarking}
& 1,452
& \xmark & \xmark & \xmark & \xmark & \xmark
\\

SimpleVQA~\cite{cheng2025simplevqa}
& 2,025
& \xmark & \xmark & \xmark & \xmark & \xmark
\\

LiveVQA~\cite{fu2025livevqa}
& 3,000
& \xmark & \xmark & \xmark & \xmark & \xmark
\\

MMSearch-Plus\textsuperscript{\(\dagger\)}~\cite{tao2026mmsearch}
& 311
& \ymark & \ymark & \xmark & \cmark & \ymark
\\

BrowseComp-VL~\cite{geng2026webwatcher}
& 399
& \xmark & \xmark & \xmark & \cmark & \xmark
\\

VDR-Bench~\cite{huang2026vision}
& 2,000
& \xmark & \xmark & \xmark & \cmark & \xmark
\\

MM-BrowseComp\textsuperscript{\(\dagger\)}~\cite{li2025mm}
& 224
& \ymark & \ymark & \xmark & \cmark & \ymark
\\

IMEB~\cite{li2026hypereyes}
& 300
& \xmark & \xmark & \xmark & \cmark & \xmark
\\

\midrule

\textbf{MI-MMSearch}
& \textbf{339}
& \cmark & \cmark & \cmark & \cmark & \cmark
\\

\bottomrule
\end{tabular}%
}

\vspace{3pt}

\parbox{\textwidth}{%
\footnotesize
\textsuperscript{\(\dagger\)}
These benchmarks contain minority subsets of questions with multiple
input images: MMSearch-Plus contains 89 out of 311 (28.6\%),
and MM-BrowseComp contains 8 out of 224 (3.6\%).
}

\end{table*}

To quantify these limitations, we introduce \textbf{MI-MMSearch} as illustrated in Figure~\ref{fig:introduction}, a benchmark designed to evaluate multimodal deep research in multi-image settings. The benchmark contains 339 questions spanning 1-image, 2-image, and 3-image scenarios, where visual information is intentionally distributed across multiple non-redundant images. Solving these tasks requires jointly reasoning over visual and textual evidence retrieved from external sources, preventing models from relying on shallow single-image retrieval shortcuts. In addition, our benchmark-generation pipeline can serve as a vision-centric multimodal data generation pipeline that constructs multi-image VQA tasks around visual relationships and distributed visual evidence, enabling naturally multimodal reasoning trajectories. Finally, we conduct extensive evaluations of state-of-the-art multimodal search agents, as well as open-source and proprietary models, and provide detailed analyses of their performance, retrieval patterns, reasoning trajectories, and failure modes as image cardinality increases.

Our contributions are summarized as follows:
\begin{enumerate}

\item \textbf{MI-MMSearch: A Multi-Image Search Benchmark.}
We introduce MI-MMSearch, a benchmark of 339 curated multimodal deep-research questions spanning 1-image, 2-image, and 3-image settings. The benchmark is specifically designed to evaluate cross-image grounding, multi-image reasoning, and multimodal evidence synthesis over visual and textual information distributed across multiple non-redundant images.

\item \textbf{Vision-Centric Multimodal Data Generation Pipeline.}
We propose a vision-centric data generation framework for constructing multi-image VQA tasks around visual relationships and distributed visual evidence. The pipeline explicitly incorporates multiple visual entities into the reasoning process, enabling multimodal search trajectories that require cross-image grounding and joint reasoning over visual and textual evidence.

\item \textbf{Comprehensive Evaluation and Analysis.}
We conduct extensive evaluations of state-of-the-art multimodal search agents, open-source models, and proprietary models on MI-MMSearch. We further analyze their retrieval patterns, reasoning trajectories, and failure modes as image cardinality increases, providing insights into the challenges of multi-image grounding, retrieval, and multimodal reasoning.
\end{enumerate}

\section{MI-MMSearch Benchmark}
Our aim is to generate VQA that are vision centric and requires model to perform multi-image visual evidence aggregation, cross-image grounding, and genuine multimodal reasoning. Our benchmark generation pipeline consists of three stages: (i) seed selection and filtering, (ii) topological enriched knowledge master graph generation and (iii) VQA generation, rephrasing and validation. We construct a topology-enriched, multimodal knowledge graph over the filtered seeds and derive complex multi-hop questions from it, each subject to a rigorous multi-stage validation pipeline. Some examples are shown in Appendix~\ref{figure:samples}

\begin{figure*}
    \centering
    \includegraphics[width=\textwidth]{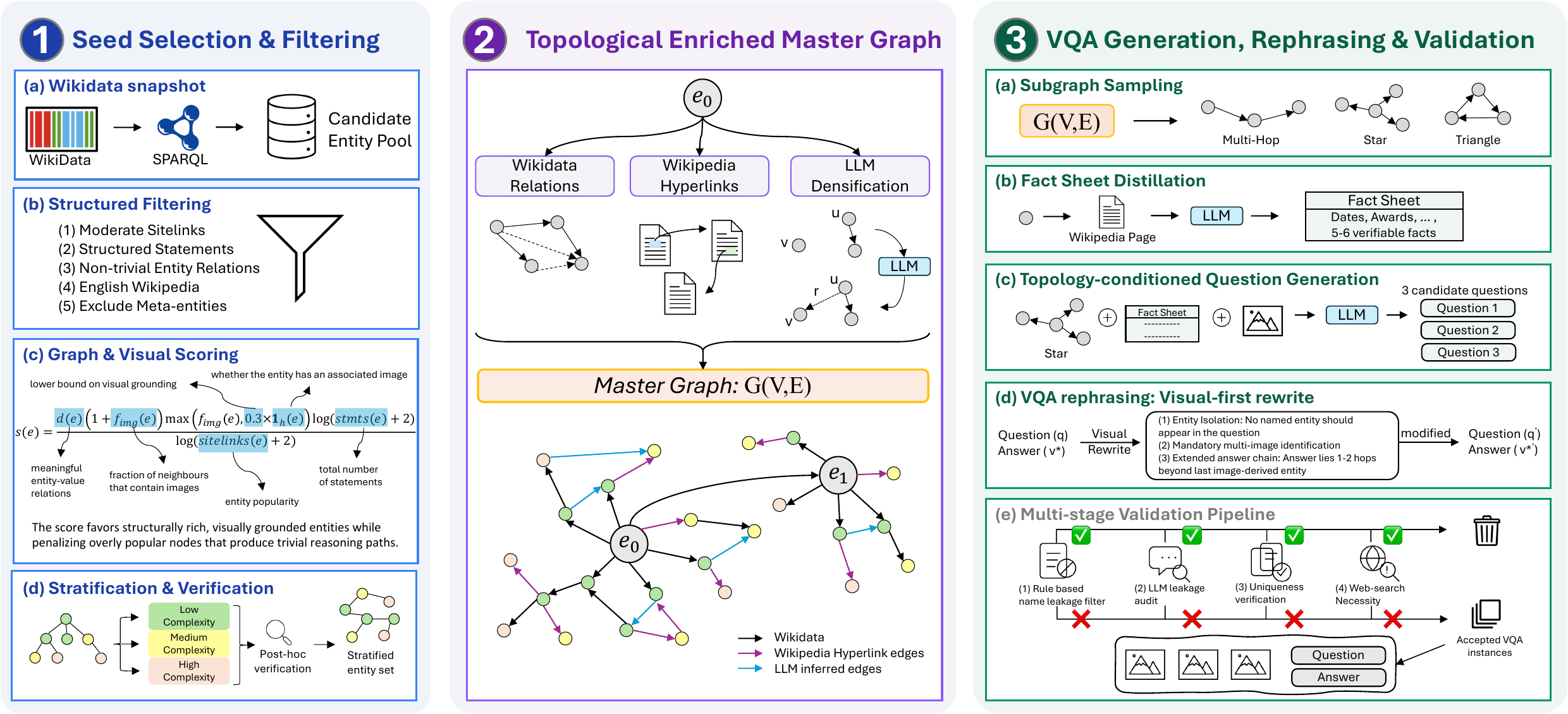}
    \caption{\textbf{MI-MMSearch:} Multi-Image Search Benchmark for Agentic Web Search}
    \label{fig:proposed}
\end{figure*}

\subsection{Seed Selection and Filtering}
\label{sec:seed_selection}
We utilize Wikidata~\cite{vrandevcic2014wikidata} as our initial knowledge base for seed filtering, due to its well-organized graph structure that can be queried using SPARQL~\cite{harris2013sparql}. We begin with a single streaming pass over a complete snapshot of Wikidata, during which we generate a ranked pool of candidate entities. To ensure both relevance and manageable complexity, entities are filtered based on structural constraints. Specifically, we retain entities that have a moderate number of Wikipedia sitelinks, a sufficient number of structured statements, and at least one non-trivial entity-valued relation after removing structural predicates such as instance of and subclass of. We further require that each entity has an associated English Wikipedia article and exclude meta-entities such as disambiguation pages, templates, and other entries that do not represent concrete real-world concepts.

Each retained entity is assigned a score using our proposed scoring function that captures both graph richness and visual grounding potential. The scoring function is defined as:

\begin{equation*}
s(e)=
\frac{
d(e)\bigl(1+f_{\mathrm{img}}(e)\bigr)
\max\!\bigl(f_{\mathrm{img}}(e),\,0.3\mathbf{1}_{h}(e)\bigr)
\log(\mathrm{stmts}(e)+2)
}{
\log(\mathrm{sitelinks}(e)+2)
}
\end{equation*}

Here, $d(e)$ denotes the number of meaningful entity-valued neighbors, $f_{\mathrm{img}}(e)$ is the fraction of those neighbors that contain images, $\mathbf{1}_{h}(e)$ indicates whether the entity itself has an associated image, $\mathrm{stmts}(e)$ is the total number of statements, and $\mathrm{sitelinks}(e)$ reflects entity popularity. The constant $0.3$ serves as a lower bound on visual grounding when the entity itself has an associated image, ensuring that entities with weakly visual neighborhoods are not excessively penalized. The additive constant $+2$ in the logarithmic terms provides numerical stability, prevents degenerate values for low-count entities, and smooths the contribution of sparse structural signals. This formulation prioritizes entities that are structurally rich and visually grounded, while penalizing overly popular nodes that tend to yield trivial or redundant reasoning paths.

To ensure diverse reasoning complexity, we categorize seed entities into different tiers based on their local graph connectivity. Lower-complexity seeds support direct visual grounding, while higher-complexity seeds enable multi-hop and multi-constraint reasoning through richer graph structures. We further verify these structural properties and balance the final seed set across complexity levels. 

\subsection{Topology-Enriched \textit{MasterGraph} generation}
\label{sec:mastergraph}

In the second stage, for each filtered seed entity $e_0$, we construct a directed, labeled multigraph $G = (V, E)$, referred to as the \textit{MasterGraph}. The node set $V$ consists of entities (identified by unique IDs), and the edge set $E \subseteq V \times \mathcal{R} \times V$ contains typed relations, where $\mathcal{R}$ denotes the set of relation labels. The edge set $E$ is derived from three sources: structured knowledge (Wikidata relations), textual co-occurrence signals obtained from the Wikipedia hyperlink structure, and language model densification.

\begin{enumerate}
    \item \textit{Wikidata Relations.} The graph is first expanded via a breadth-first search up to depth two over entity-valued relations derived from structured knowledge, producing a neighborhood $V$ centered at $e_0$. We retain only semantically meaningful predicates, resulting in a subgraph that captures the most relevant relational structure.
    
    \item \textit{Wikipedia Hyperlink Structure.} We incorporate textual co-occurrence signals by introducing additional edges between entities that are linked via the Wikipedia hyperlink structure, thereby enriching $E$ with complementary cross-source information.
    
    \item \textit{Language Model Densification.} To further densify the graph, we introduce an LLM-based edge augmentation step. Candidate node pairs $(u, v) \in V \times V$ are selected based on partial structural connectivity (e.g., sharing common higher-order neighbors but lacking a direct edge). A language model is then prompted with textual summaries of $u$ and $v$ to infer whether a specific, verifiable relation $r \in \mathcal{R}$ exists. When validated, the edge $(u, r, v)$ is added to $E$, increasing graph density and promoting reasoning across heterogeneous sources.
\end{enumerate}

\subsection{VQA Generation, Re-phrasing and Validation}
\label{sec:vqa_generation}

Given a MasterGraph $G = (V, E)$, we construct a set of VQA instances by sampling subgraphs $G' = (V', E')$, where $V' \subseteq V$ and $E' \subseteq E$. Each sampled subgraph defines an independent reasoning task whose complexity is governed by its topology. Specifically, we consider: (i) \textit{path-like} subgraphs that require sequential multi-hop reasoning, (ii) \textit{star-shaped} subgraphs that impose multi-constraint aggregation, and (iii) \textit{convergent triangle subgraphs or fully connected} subgraphs that necessitate joint reasoning across multiple entities. For each subgraph, the answer corresponds to a designated node $v^* \in V'$, whose identification depends on the structural reasoning demands of $G'$.

\paragraph{Fact-sheet distillation.}
To ground question generation while preventing information leakage, we propose a fact-sheet distillation step. We first distill a concise fact sheet for each node $v \in V'$. An LLM is prompted with the full Wikipedia article of $v$ and instructed to extract five to eight verifiable facts, prioritizing dates, works, awards, numerical attributes, and distinctive relationships. Crucially, the model is explicitly instructed to omit the names of the answer node and all intermediate entities. These redacted fact sheets serve as controlled context for downstream question generation.

\paragraph{Topology-conditioned question generation.}
For each subgraph $G'$, we generate three candidate questions using topology-aware prompts. The input to the generator includes: (i) the relational structure of $G'$, (ii) the distilled fact sheets, and (iii) associated images. Prompt templates are tailored to subgraph topology: chain prompts enumerate sequential hops and relations to induce $k$-step reasoning; hub prompts require satisfying multiple independent constraints grounded in distinct nodes; and triangle or tetrahedron prompts emphasize cross-source edges, encouraging reasoning over heterogeneous relations. Images are embedded directly into the multimodal prompt, with entities referenced by positional identifiers (e.g., ``Image 1'', ``Image 2'') rather than names. To promote diversity, the three candidates are required to originate from different entry points within the subgraph.

\paragraph{Re-phrasing}
Questions generated directly from the MasterGraph often contain abundant textual cues such as named entities, geographical facts, historical context, and descriptive attributes that allow a model to reach the correct answer without examining the provided images. To eliminate this shortcut, we propose a \emph{visual-first rewrite} procedure that transforms each candidate question into a visually grounded, image-mandatory puzzle.

Formally, let $q$ be a generated candidate with associated images $\mathcal{I} = \{I_1, \ldots, I_k\}$ and ground-truth answer $v^*$. The rewrite produces a new question $\hat{q}$ satisfying three structural invariants.

\begin{enumerate}
    \item \textit{Entity isolation:} $\hat{q}$ contains no named entity that appears in or is directly inferable from any $I_i \in \mathcal{I}$. Entities are referenced only by neutral positional identifiers (e.g.\ ``the subject shown in Image~1'') and, at most, one visual anchor per image, a brief phrase describing something \emph{literally readable} from the image.

    \item \textit{Mandatory multi-image identification:} each $I_i$ must depict a distinct real-world entity, and $\hat{q}$ must require the solver to identify every image; removing any single $I_i$ must render $\hat{q}$ unanswerable.

    \item \textit{Extended answer chain:} the final answer must lie 1--2 hops \emph{beyond} the last image-derived entity, requiring multi-hop web research that cannot be bypassed by text search alone.
\end{enumerate}

The rewrite is performed by an LLM operating in a ReAct loop~\cite{yao2022react} with access to \texttt{text\_search} and \texttt{web\_visit} tools. The model is first instructed to strip all textual hints from $q$, deleting any clause that names, describes, or contextualises an image entity, yielding a minimal residual. It then designs a sequential dependency chain in which each image unlocks exactly one fact that no other image can provide, and extends this chain outward to $v^*$ via verifiable research hops. Questions for which the model fails to produce a structurally valid rewrite are discarded and do not enter the validation pipeline.

\paragraph{Validation Pipeline.}
All generated question candidates are subjected to a multi-stage re-phrasing validation pipeline designed to ensure correctness, non-triviality, uniqueness of answer and the absence of information leakage. Let $\mathcal{Q}$ denote the set of generated candidates. Each question $q \in \mathcal{Q}$ is evaluated sequentially and is \emph{immediately rejected} upon failure at any stage. A question is retained if and only if it satisfies all validation criteria.

Formally, we define validation functions $f_i : \mathcal{Q} \rightarrow \{0,1\}$ for $i \in \{1,2,3,4\}$, where $f_i(q)=1$ indicates that $q$ passes stage $i$; a question is accepted if $\prod_{i=1}^{4} f_i(q)=1$.

\begin{enumerate}
  \item \textit{Rule-based Name Leakage Filter.}
  Let $\mathcal{E}_{\text{forbidden}} \subseteq V'$ denote the set of restricted entities, including the target answer node $v^*$ and all intermediate nodes in the reasoning path. A candidate question $q$ is rejected if it contains any string that exactly matches an element of $\mathcal{E}_{\text{forbidden}}$. This stage eliminates trivial instances arising from explicit answer disclosure.

  \item \textit{LLM-based Leakage Audit.}
  To capture implicit or paraphrased leakage beyond exact string matching, we employ an LLM-based auditor. The auditor evaluates whether $q$ reveals any forbidden entity through indirect descriptions, aliases, or uniquely identifying attributes. 

  \item \textit{Uniqueness Verification.}
  We ensure that each question admits a single, well-defined answer. An LLM-based judge evaluates whether the multimodal inputs (text and images) lead to a unique entity $v^*$. If multiple plausible answers exist or the answer is ambiguous under reasonable interpretation, the question is rejected.

  \item \textit{Web-search Necessity Check.}
  We enforce dual criteria balancing difficulty and verifiability:
  \begin{itemize}
    \item \emph{Non-triviality:} If an LLM can correctly answer $q$ without external retrieval, then $q$ is deemed insufficiently challenging and rejected.
    \item \emph{Verifiability:} If the LLM fails to confirm the correct answer even when provided with $v^*$ as a hint and access to external evidence, then $q$ is considered ill-posed and rejected.
  \end{itemize}
\end{enumerate}

We retain only those VQA instances that pass the proposed multi-stage validation pipeline. Finally, we conduct human validation of the designed VQA questions to ensure that they require evidence aggregation across multiple images and that their answers can be verified using external evidence. However, this process may still be subject to human error. Additional details on benchmark statistics and human validation are provided in Appendix~\ref{sec:benchmark_statistics} and~\ref{sec_supp:mastergraph}.

\subsection{System Design and Efficiency}
\label{sec:system_design}
The pipeline is designed to operate entirely offline, with both structured knowledge (Wikidata) and textual data (Wikipedia) served from local snapshots. This eliminates dependence on external APIs and ensures stable, high-throughput generation. To improve efficiency, all textual and visual resources associated with nodes $V$ are preloaded and cached, allowing multiple QA instances derived from the same graph to reuse shared data and significantly reduce redundant I/O. Graph traversal issues one batched SQL query per BFS depth level, rather than one query per node, reducing database round-trips from $O(|V|)$ to $O(d)$, where $d$ is the traversal depth. LLM-based edge augmentation and QA generation calls are executed in parallel across multiple workers. Finally, outputs are written incrementally, enabling fault-tolerant execution and seamless recovery without duplicating previously generated VQA instances.
\section{Experiments}
\begin{table*}[t]
\centering
\scriptsize

\resizebox{0.85\textwidth}{!}{
\begin{tabular}{lcccc}
\toprule
\textbf{\shortstack[t]{Models}} &
\textbf{\shortstack[t]{Overall}} &
\textbf{\shortstack[t]{Num Images 1\\(98)}} &
\textbf{\shortstack[t]{Num Images 2\\(144)}} &
\textbf{\shortstack[t]{Num Images 3\\(97)}} \\
\midrule

\rowcolor{directcolor}
\multicolumn{5}{c}{\textbf{Direct Inference}} \\
\midrule

Gemini-2.5-Flash            & 13.56 & 16.32 & 12.50 & 12.37 \\
Gemini-2.5-Pro              & 23.59 & 24.48 & 24.30 & 21.64 \\
Gemini-3-Flash-Preview      & 29.49 & 28.57 & 31.94 & 26.80 \\
Claude-4.6-Sonnet           & 10.61 & 10.20 & 9.72  & 12.37 \\
Claude-4.7-Opus             & 19.46 & 13.26 & 22.22 & 21.64 \\
gpt-4o                                  & 12.68 & 14.28 & 9.02  & 16.49 \\
gpt-5.2                                 & 6.19  & 7.14  & 6.94  & 4.12  \\
\midrule
Qwen3-VL-8B-Instruct         & 1.76  & 2.04  & 2.08  & 1.03  \\
Qwen3-VL-8B-Thinking         & 8.55  & 10.20 & 6.94  & 9.27  \\
Qwen3-VL-30B-A3B-Instruct    & 3.83  & 8.16  & 2.77  & 1.03  \\
Qwen3-VL-30B-A3B-Thinking    & 4.12  & 7.14  & 2.08  & 4.12  \\

\midrule
\rowcolor{agentcolor}
\multicolumn{5}{c}{\textbf{Agent Inference}} \\
\midrule

Gemini-2.5-Flash             & 46.31 & 52.04 & 48.61 & 37.11 \\
Gemini-2.5-Pro               & 56.63 & 62.24 & 59.72 & 46.39 \\
Gemini-3-Flash-Preview       & 72.27 & 75.51 & 73.61 & 67.01 \\
Claude-4.6-Sonnet            & 69.02 & 72.44 & 70.13 & 63.91 \\
Claude-4.7-Opus              & 69.61 & 74.48 & 70.13 & 63.91 \\
gpt-4o                                  & 28.31 & 32.65 & 27.08 & 25.77 \\
gpt-5.2                                 & 57.52 & 57.14 & 61.11 & 52.57 \\
\midrule
Qwen3-VL-8B-Instruct         & 8.25  & 10.20 & 9.72  & 4.12  \\
Qwen3-VL-8B-Thinking         & 8.84  & 13.26 & 5.55  & 9.27  \\
Qwen3-VL-30B-A3B-Instruct    & 14.45 & 20.40 & 13.88 & 9.27  \\
Qwen3-VL-30B-A3B-Thinking    & 12.38 & 22.44 & 8.33  & 8.24  \\
\midrule
MMSearch-R1-7B                          & 4.71  & 10.20 & 2.08  & 3.09  \\
DeepEyes-V2-7B                          & 3.83  & 6.12  & 3.47  & 2.06  \\
WebWatcher-7B                           & 14.15 & 24.48 & 11.80 & 7.21  \\
Vision-DeepResearch-8B                  & 14.74 & 30.61 & 10.41 & 5.15  \\
\bottomrule
\end{tabular}
}

\caption{\textbf{Model performance on MI-MMSearch.}
Accuracy (\%) under direct inference and agent inference.}
\label{tab:model_comparison}
\end{table*}
\subsection{Experimental Setup}
\label{sec:experimental_setup}
We evaluate our benchmark on a diverse set of MLLMs. We compare against proprietary models, including Gemini-2.5-Flash~\cite{google2025gemini25flash}, Gemini-2.5-Pro~\cite{google2025gemini25pro}, Gemini-3-Flash-Preview~\cite{google2025gemini3flash}, Claude Sonnet 4.6~\cite{anthropic2026claudesonnet46}, Claude Opus 4.7~\cite{anthropic2026claudeopus47}, gpt-4o~\cite{hurst2024gpt}, and gpt-5.2~\cite{openai2025gpt52}. The open-source models are drawn from the Qwen3-VL~\cite{bai2025qwen3} family and include both instruct and reasoning variants with 8B and 30B parameters: Qwen3-VL-8B-Instruct, Qwen3-VL-8B-Thinking, Qwen3-VL-30B-A3B-Instruct, and Qwen3-VL-30B-A3B-Thinking. We also compare against recent multimodal agents with deep-search capabilities, including MMSearch-R1~\cite{wu2025mmsearch}, DeepEyesV2~\cite{hong2026deepeyesv2}, WebWatcher~\cite{geng2026webwatcher}, and Vision-Deep-Research~\cite{huang2026vision}. 

We evaluate all models under two paradigms: direct inference and agent inference. In the direct-inference setting, models have no access to external tools and generate answers using only their internal knowledge. In the agent-inference setting, models are equipped with a set of multimodal tools that provide access to information retrieved from the web. All models use the same system prompt, which follows a ReAct-style template~\cite{yao2022react}. For a fair comparison, all evaluations use the same judge prompt and judge model, namely gpt-4o. The judge performs semantic matching between the predicted answer and the ground truth.
\subsection{Results and Analysis}
\label{sec:main_results}

\textbf{External Search is Required: Direct vs. Agent Inference.}
External search substantially improves performance across most models, with agent inference consistently outperforming direct inference; for example, Gemini-3-Flash-Preview improves from 29.49\% to 72.27\%, while Claude-4.6-Sonnet increases from 10.61\% to 69.02\% as shown in Table~\ref{tab:model_comparison}. These gains indicate that MI-MMSearch strongly depends on external multimodal retrieval and tool-assisted reasoning rather than relying solely on models' parametric knowledge.

\textbf{Proprietary vs.\ Open-Source vs.\ Multimodal Deep-Search Agents.}
Proprietary models outperform open-source models and existing multimodal deep-search agents on MI-MMSearch, as shown in Table~\ref{tab:model_comparison}. Open-source models perform poorly and degrade sharply as the number of input images increases, suggesting limitations in jointly grounding and reasoning over multiple visual inputs. A similar trend is observed for specialized multimodal deep-search agents: Vision-DeepResearch-8B drops from $30.61\%$ on 1-image questions to $5.15\%$ on 3-image questions, while WebWatcher-7B decreases from $24.48\%$ to $7.21\%$. In contrast, stronger proprietary agents are more robust, although their performance also declines with increasing image cardinality. Gemini-3-Flash-Preview drops from $75.51\%$ to $67.01\%$, while Claude-4.6-Sonnet decreases from $72.44\%$ to $63.91\%$. These results suggest that open-source models and specialized deep-search agents are particularly challenged by settings that require reasoning over visual evidence distributed across multiple images. Additionally, we report the human performance on the benchmark in Appendix~\ref{sec:additional_results}.

\begin{figure*}[!t]
    \definecolor{failureBlue}{RGB}{0,122,255}
    \definecolor{failureRed}{RGB}{255,59,48}
    \newsavebox{\failureModesPanel}
    \sbox{\failureModesPanel}{%
        \begin{minipage}{0.65\textwidth}
            \input{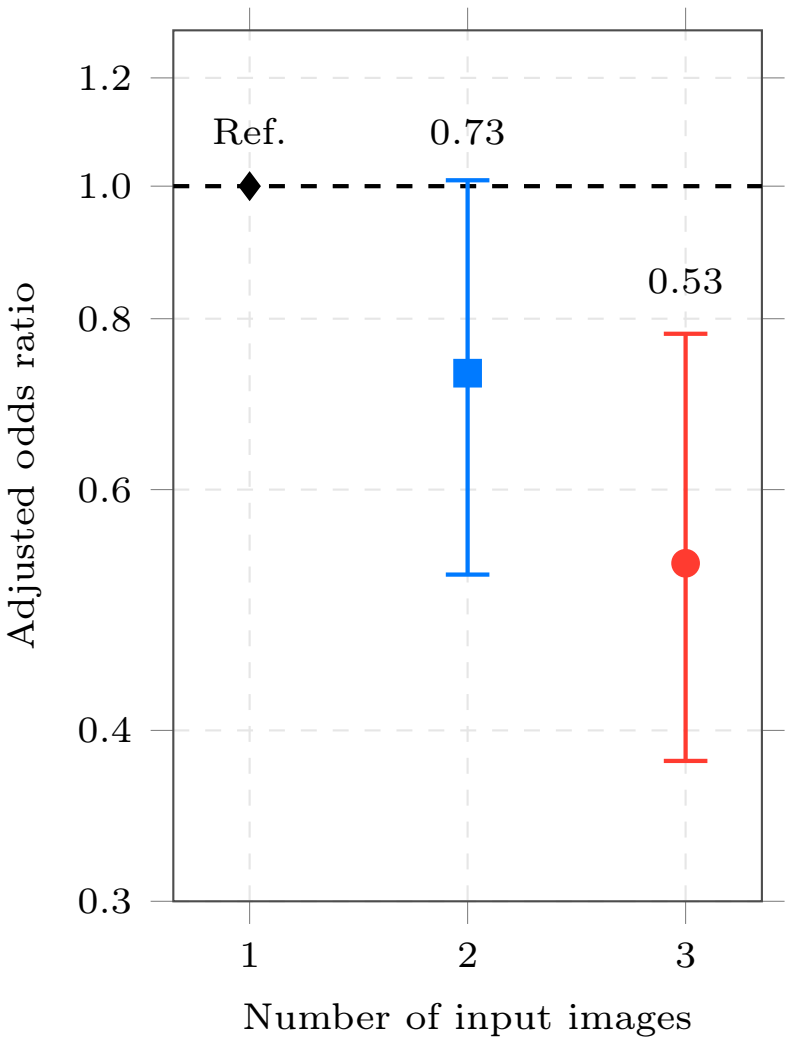}
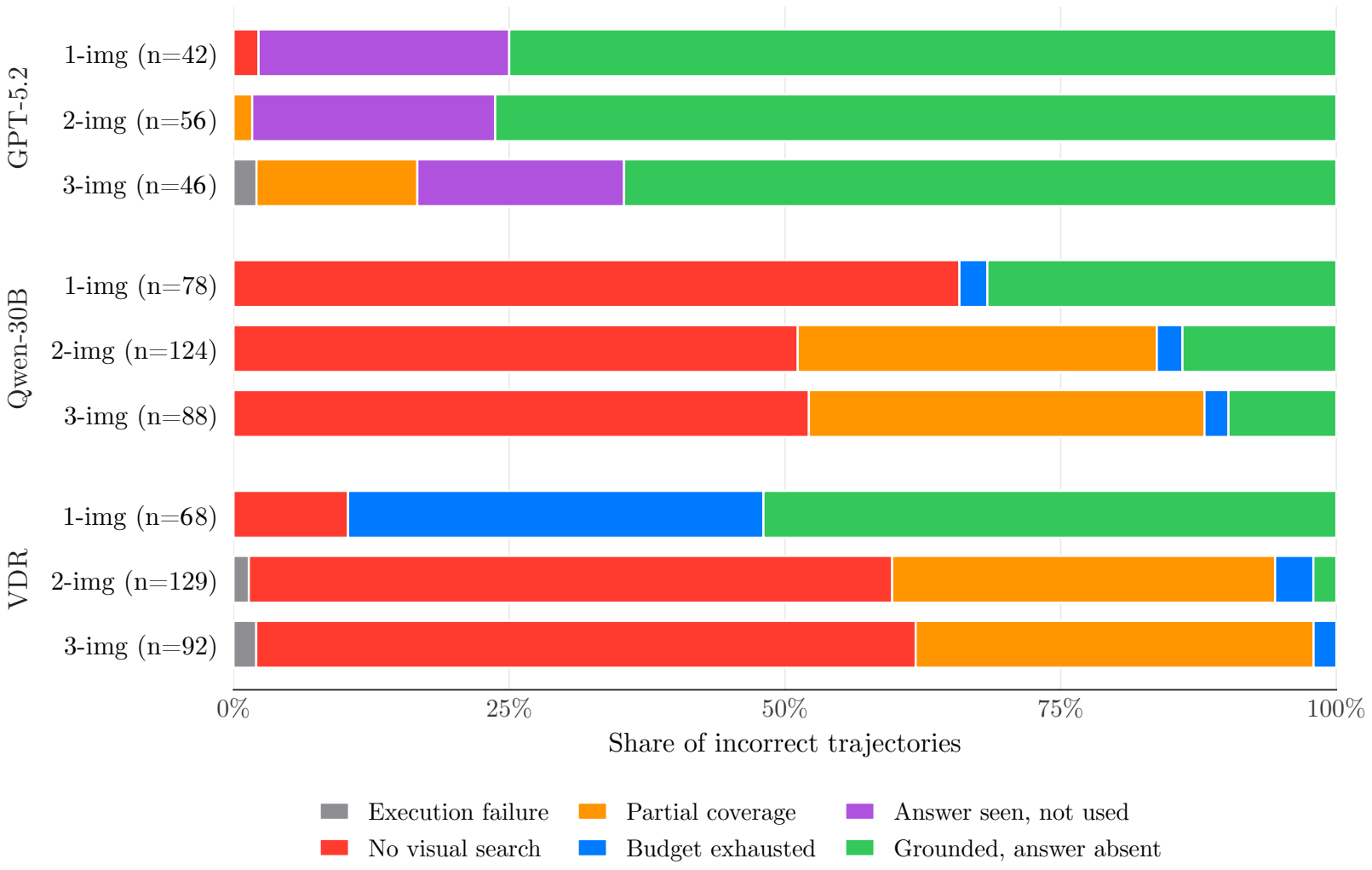
        \end{minipage}%
    }
    \centering
    \begin{subfigure}[t]{0.33\textwidth}
        \vspace{0pt}
        \begin{minipage}[t][\dimexpr\ht\failureModesPanel+\dp\failureModesPanel\relax][t]{\linewidth}
        \vspace{0pt}
        \centering
        \begin{tikzpicture}
        \begin{axis}[
            width=\linewidth,
            height=\dimexpr\ht\failureModesPanel+\dp\failureModesPanel\relax,
            xmin=0.65,
            xmax=3.35,
            ymode=log,
            ymin=0.3,
            ymax=1.3,
            xlabel={Number of input images},
            ylabel={Adjusted odds ratio},
            xtick={1,2,3},
            ytick={0.3,0.4,0.6,0.8,1.0,1.2},
            yticklabels={0.3,0.4,0.6,0.8,1.0,1.2},
            grid=major,
            grid style={dashed, gray!20},
            axis line style={black!70},
            tick align=outside,
            tick label style={font=\scriptsize},
            label style={font=\scriptsize},
        ]
        \addplot[black, dashed, thick] coordinates {
            (0.65,1) (3.35,1)
        };
        \addplot[failureBlue, thick] coordinates {
            (2,0.52) (2,1.01)
        };
        \addplot[failureBlue, thick] coordinates {
            (1.9,0.52) (2.1,0.52)
        };
        \addplot[failureBlue, thick] coordinates {
            (1.9,1.01) (2.1,1.01)
        };
        \addplot[failureRed, thick] coordinates {
            (3,0.38) (3,0.78)
        };
        \addplot[failureRed, thick] coordinates {
            (2.9,0.38) (3.1,0.38)
        };
        \addplot[failureRed, thick] coordinates {
            (2.9,0.78) (3.1,0.78)
        };
        \addplot[only marks, black, mark=diamond*, mark size=2.5pt]
            coordinates {(1,1)};
        \addplot[only marks, failureBlue, mark=square*, mark size=2.5pt]
            coordinates {(2,0.73)};
        \addplot[only marks, failureRed, mark=*, mark size=2.5pt]
            coordinates {(3,0.53)};
        \node[anchor=south, font=\scriptsize]
            at (axis cs:1,1.04) {Ref.};
        \node[anchor=south, font=\scriptsize]
            at (axis cs:2,1.04) {$0.73$};
        \node[anchor=south, font=\scriptsize]
            at (axis cs:3,0.81) {$0.53$};
        \end{axis}
        \end{tikzpicture}
        \end{minipage}
        \caption{Image-cardinality effect.}
        \label{fig:adjusted_image_cardinality}
    \end{subfigure}\hfill
    \begin{subfigure}[t]{0.65\textwidth}
        \vspace{0pt}
        \centering
        \usebox{\failureModesPanel}
        \caption{Failure modes.}
        \label{fig:failure_modes}
    \end{subfigure}
    \captionsetup{skip=7pt}
    \caption{\textbf{Image cardinality and agent failure modes.}
    (a) Odds ratios of correct answers, adjusted for question difficulty
    and model fixed effects, relative to one-image questions (dashed line).
    Error bars show 95\% bootstrap confidence intervals.
    (b) Failure-mode distributions among incorrect trajectories by model
    and image count.}
    \label{fig:cardinality_and_failures}
\end{figure*}
\textbf{Effect of Image Cardinality on Performance.}
Model performance generally decreases as the number of
input images increases, as shown in Table~\ref{tab:model_comparison}. However, this trend could also arise if the 1-, 2-, and 3-image subsets differ systematically in question difficulty. We therefore examine whether the observed degradation persists after accounting for this potential confound. Since these splits contain different questions, we control for question difficulty using the fraction of direct-inference models that correctly solve each item. Specifically, for question $q$ and model $m$, we fit

\[
\operatorname{logit} P(Y_{qm}=1)
=
\beta_0
+\beta_2 \mathbb{I}(N_q=2)
+\beta_3 \mathbb{I}(N_q=3)
+\gamma D_q
+\alpha_m,
\]

where $Y_{qm}$ indicates whether model $m$ answers question $q$ correctly,
$N_q$ is the number of input images, $D_q$ is the direct-inference solve rate
of the question, $\alpha_m$ denotes model fixed effects, and $\beta_0$ is the
intercept corresponding to the baseline log-odds for the reference model on a
1-image question when $D_q=0$. The odds ratio for each image-count condition
is obtained as $\mathrm{OR}=e^{\beta}$, with 1-image questions serving as the
reference ($\mathrm{OR}=1$). As shown in
Figure~\ref{fig:adjusted_image_cardinality}, after controlling for question
difficulty and model-specific performance, 3-image questions have an odds ratio
of $0.53$ (95\% CI $0.38$--$0.78$), corresponding to $47\%$ lower odds of a
correct answer than 1-image questions. We estimate the 95\% confidence interval
using question-level cluster bootstrap resampling~\cite{cameron2008bootstrap},
preserving all model outcomes for a sampled question within the same resampled
cluster; the interval is given by the 2.5th and 97.5th percentiles of the
resulting bootstrap estimates. Since the entire confidence interval lies below
the reference value of $\mathrm{OR}=1$, 3-image questions consistently exhibit
lower odds of being answered correctly than 1-image questions across the range
of estimates supported by the data. Thus, the observed degradation is not
explained solely by differences in question difficulty, indicating that
increased image cardinality itself introduces an additional challenge for agents.

\textbf{Does the benchmark demand interleaved tool calls?}
Yes a subset does, and the ordering of tool use matters. We evaluate Qwen3VL-30B-A3B-Instruct on MI-MMSearch questions under two policies that differ only in the permitted tool-call order: \emph{unrestricted}, where the agent may invoke tools in any order, and \emph{blocked}, where the first \texttt{text\_search} or \texttt{web\_visit} call permanently disables all three image tools, forcing visual grounding to precede textual research. The system prompt, tool schemas, 50-turn budget, retrieval backend, and judge are held fixed, and the comparison is paired at the question level. Under the unrestricted policy, the agent does interleave tool use, issuing an average of 0.65 image calls per question after its first web query. Restricting this behavior reduces accuracy from $14.45\%$ to $9.97\%$, a difference of $+4.48$ points in favor of unrestricted tool use (95\% CI $[+1.4,+9.7]$, McNemar $p{=}0.015$). The effect is larger among the 128 questions for which interleaving occurs under the unrestricted policy, where the accuracy difference is $+8.6$ points. We observe that agents often revisit the visual inputs after textual retrieval fails to resolve an entity, indicating that successful reasoning can require alternating between visual grounding and textual research. This behavior demonstrates that a subset of MI-MMSearch naturally elicits interleaved image-text tool use, with agents dynamically switching between visual and textual retrieval as the reasoning process unfolds.

\begin{SCtable}[0.8][t]
\centering
\begin{tabular}{lccc}
\toprule
Variant & Acc.\ (\%) & $\Delta$ (pt) & $p$ (McNemar) \\
\midrule

\rowcolor{gray!20}
\multicolumn{4}{l}{\emph{3-image questions} ($n=97$)} \\
$q(I_1,I_2,I_3)$
  & 63.91 & --- & --- \\
$q(\varnothing,I_2,I_3)$
  & 28.7 & $-35.21$ & $2.5\!\times\!10^{-5}$ \\
$q(I_1,\varnothing,I_3)$
  & 34.7 & $-29.21$ & $3.2\!\times\!10^{-4}$ \\
$q(I_1,I_2,\varnothing)$
  & 29.7 & $-34.21$ & $4.2\!\times\!10^{-5}$ \\
$q(\varnothing,\varnothing,\varnothing)$
  & 6.19 & $-57.72$ & --- \\
\midrule

\rowcolor{gray!20}
\multicolumn{4}{l}{\emph{2-image questions} ($n=144$)} \\
$q(I_1,I_2)$
  & 70.13 & --- & --- \\
$q(\varnothing,I_2)$
  & 34.0 & $-36.13$ & $8.1\!\times\!10^{-8}$ \\
$q(I_1,\varnothing)$
  & 30.7 & $-39.43$ & $5.2\!\times\!10^{-9}$ \\
$q(\varnothing,\varnothing)$
  & 16.67 & $-53.46$ & --- \\
\bottomrule
\end{tabular}
\caption{
\textbf{Leave-one-image-out inference.}
$\varnothing$ denotes an empty image slot;
the number of image slots, positions of the
remaining images, and question text are unchanged.
$\Delta$ denotes the change in accuracy from
the full-input baseline, and $p$ is the exact
McNemar test $p$-value from discordant pairs.
}
\label{tab:mib-loio}
\end{SCtable}
\textbf{Are all images necessary to answer the question?}
To test the contribution of individual images in MI-MMSearch, we perform leave-one-image-out inference with Claude Sonnet 4.6. As shown in Table~\ref{tab:mib-loio}, removing any single image causes a substantial drop in performance. On 3-image questions, accuracy decreases from 63.91\% to 28.7--34.7\%, corresponding to drops of 29.21--35.21 percentage points, while on 2-image questions it decreases from 70.13\% to 30.7--34.0\%, with drops of 36.13--39.43 percentage points. All reductions are statistically significant under McNemar's exact test. The remaining accuracy of roughly 30\% may arise in part because the agent can make a plausible guess from the remaining inputs or because search results retrieved using those inputs sometimes reveal the entity depicted in the withheld image. The consistent accuracy drops across image positions support the design of MI-MMSearch as a benchmark that challenges agents to aggregate evidence across multiple distinct images. Furthermore, removing all images reduces accuracy to just 6.19\% and 16.67\% on 3-image and 2-image questions, respectively, further demonstrating the importance of visual evidence for solving these tasks.

\textbf{Where do failures occur?}
Figure~\ref{fig:failure_modes} reveals two distinct failure modes in current multimodal search agents. Stronger proprietary models generally retrieve the required visual evidence but do not always aggregate and reason over it correctly, while open-source agents often fail earlier by not grounding all visual entities. GPT-5.2 generally searches the full image set, but its incorrect trajectories reveal a downstream evidence aggregation problem. Among incorrect trajectories, the gold answer already appears in the retrieved tool evidence but is not used in the final answer in 23\%, 22\%, and 19\% of one-, two-, and three-image cases, respectively. Thus, even when the required evidence is present in the reasoning trajectory, GPT-5.2 can fail to aggregate distributed evidence and use it in the final reasoning process. This shows that visual search coverage alone is insufficient: models must also aggregate and reason over evidence distributed across multiple retrieval steps. In contrast, open-source agents fail at an earlier stage by not grounding all visual entities. For Qwen3-VL-30B-A3B-Instruct, 84\% and 88\% of incorrect two- and three-image trajectories leave at least one image unsearched; for Vision-DeepResearch, this rises to 93\% and 96\%. Since MI-MMSearch requires each image to provide a distinct, necessary visual entity and a complementary constraint, these trajectories attempt to answer after grounding only a subset of the visual evidence, or without visual search at all. As image cardinality increases, this shortcut becomes increasingly brittle, leading to the sharp degradation on multi-image questions. Taken together, these failure modes reflect the central challenge of MI-MMSearch: GPT-5.2 often retrieves the necessary evidence but fails to aggregate and reason over it, whereas open-source agents frequently fail to retrieve and ground the full set of visual evidence required for multi-image reasoning.

\section{Conclusion}
We introduce MI-MMSearch, a multi-image benchmark for evaluating multimodal deep-search systems under genuine cross-image reasoning demands. The benchmark contains 339 questions spanning 1-image, 2-image, and 3-image settings, generated using a vision-centric pipeline that constructs examples requiring distributed visual evidence aggregation and cross-image grounding, while eliciting interleaved image–text search calls. Our evaluations show that current multimodal agents degrade as image cardinality increases, even after accounting for question difficulty. Through extensive analysis, we identify persistent limitations in cross-image grounding, distributed visual evidence aggregation, and multimodal reasoning in current models, highlighting the need for more robust vision-centric research agents.

\section*{Ethics Statement}
This work introduces a benchmark for evaluating multimodal agents that perform image-based retrieval and web search. Such systems may inherit biases, inaccuracies, or outdated information from external knowledge sources and retrieved web content, potentially affecting both benchmark construction and model responses. Reverse-image search and web retrieval may also surface copyrighted, sensitive, or otherwise inappropriate content. In addition, the use of Wikidata and Wikipedia can reflect uneven coverage across geographic regions, cultures, and entity types. We therefore encourage responsible use of MI-MMSearch, including appropriate source attribution, careful handling of retrieved content, and human oversight when multimodal search agents are applied in sensitive or high-stakes settings.

\section*{Reproducibility Statement}
To support reproducibility of MI-MMSearch, we describe seed selection and filtering in Section~\ref{sec:seed_selection}, topology-enriched \textit{MasterGraph} construction in Section~\ref{sec:mastergraph}, and topology-conditioned question generation, visual-first rewriting, and multi-stage validation in Section~\ref{sec:vqa_generation}. Section~\ref{sec:system_design} details the generation pipeline's offline data access, resource caching, and execution strategy. Section~\ref{sec:experimental_setup} describes the experimental setup. The appendix specifies the agent harness, inference settings, and turn budgets (Section~\ref{section:impl_agent}), retrieval tools and caching strategy (Section~\ref{section:impl_tools}), model access (Section~\ref{section:impl_models}), and evaluation procedure and judging parameters (Section~\ref{section:impl_eval}). The exact prompts for search agents, summarization, and LLM-based judging are provided in Section~\ref{section:prompts}. Together, these details are intended to enable researchers to reproduce the benchmark-generation procedure, implement the evaluation framework, and independently verify the reported results.

\definecolor{textgray}{HTML}{6E6E73}
\makeatletter
\newcommand\applefootnote[1]{%
  \begingroup
  \renewcommand\thefootnote{}%
  \renewcommand\@makefntext[1]{\noindent##1}%
  \footnote{#1}%
  \addtocounter{footnote}{-1}%
  \endgroup
}
\makeatother

\applefootnote{ \textcolor{textgray}{\sffamily Apple and the Apple logo are trademarks of Apple Inc., registered in the U.S. and other countries and regions.}}

\bibliography{biblio}
\bibliographystyle{plainnat}
\newpage
\appendix
\section*{Appendix}
\appendix
\counterwithin{figure}{section}
\counterwithin{table}{section}
\fancypagestyle{appendixfooter}{
  \fancyhf{} 
  \renewcommand{\headrulewidth}{0pt}
  \renewcommand{\footrulewidth}{0pt}
  \fancyfoot[L]{\hyperlink{appendix-start}{\textbf{\textit{Go to Appendix Index}}}}
  \fancyfoot[C]{\thepage}
}

\hypertarget{appendix-start}{}
\pagestyle{appendixfooter}

In the appendix, we provide our LLM usage statement, benchmark statistics, details of the proposed mastergraph generation process, and additional results. We also elaborate on implementation details and provide the prompts used for evaluation to ensure reproducibility. Finally, we present representative examples from our proposed benchmark.
\vspace{1.5em}

\DoToC
\clearpage

\onecolumn
\section{LLM Usage Statement}
We used large language models (LLMs) as supportive tools in this work. They were employed to assist with generating and debugging portions of the code, creating and refining visualizations, and improving the clarity of the manuscript through proofreading, grammar checking, and stylistic polishing. The role of LLMs was limited to these supportive tasks; all substantive research ideas, methodological decisions, analyses, and interpretations were developed and validated independently by the authors.
\section{Benchmark Statistics}
\label{sec:benchmark_statistics}

We provide a detailed statistical breakdown of MI-MMSearch
to characterize its composition, visual input distribution,
and topical diversity.
\begin{table}[t]
    \centering
    \small
    \setlength{\tabcolsep}{5pt}
    \renewcommand{\arraystretch}{1.12}
    \begin{tabular}{lr}
        \toprule
        \textbf{Statistic} & \textbf{Value} \\
        \midrule

        \multicolumn{2}{l}{\textit{Dataset Composition}} \\
        Total questions                 & 339 \\
        Unique questions                & 339 \\

        \midrule
        \multicolumn{2}{l}{\textit{Image Cardinality}} \\
        Questions with no images        & 0 (0.0\%) \\
        Questions with one image        & 98 (28.9\%) \\
        Questions with two images       & 144 (42.5\%) \\
        Questions with three images     & 97 (28.6\%) \\
        Questions with multiple images  & 241 (71.1\%) \\

        \midrule
        \multicolumn{2}{l}{\textit{Text Length (Characters)}} \\
        Average question length         & 435.79 \\
        Maximum question length         & 749 \\
        Average answer length           & 14.47 \\
        Maximum answer length           & 101 \\

        \bottomrule
    \end{tabular}
    \caption{Benchmark statistics of MI-MMSearch
    }
    \label{tab:benchmark_statistics}
\end{table}
\paragraph{Dataset Composition.}
As shown in Table~\ref{tab:benchmark_statistics},
MI-MMSearch comprises 339 unique questions spanning
single-image and multi-image settings. Specifically, the
benchmark contains 98 (28.9\%) single-image questions,
144 (42.5\%) two-image questions, and 97 (28.6\%)
three-image questions. Overall, 71.1\% of the benchmark
consists of questions involving multiple input images,
reflecting our emphasis on cross-image grounding,
distributed visual evidence aggregation, and multi-image
reasoning. Every question contains at least one image,
consistent with our vision-centric benchmark design.

\paragraph{Question and Answer Characteristics.}
The average question length is 435.79 characters, with
a maximum length of 749 characters. In contrast, the
ground-truth answers are relatively concise, with an
average length of 14.47 characters and a maximum length
of 101 characters. This asymmetry reflects the nature
of our benchmark: questions encode multiple relational
constraints and may require extensive multimodal search
and reasoning, while the final answers are typically
short and specific. The concise answer format also
facilitates answer-level evaluation without requiring
the assessment of long-form generated responses.

\begin{figure*}[t]
    \centering
    \includegraphics[width=0.95\textwidth]
    {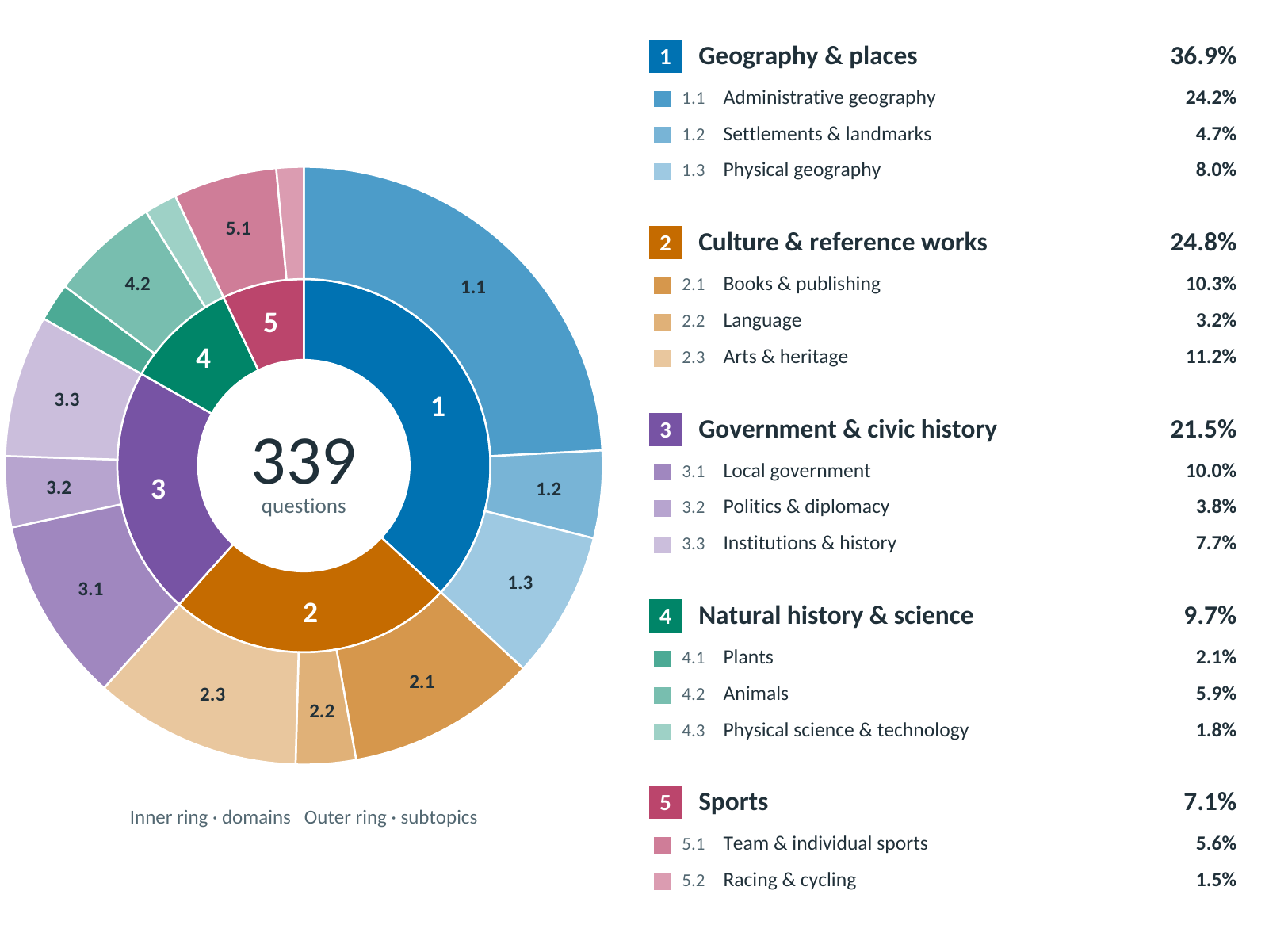}
    \caption{Topic distribution of
        MI-MMSearch.
        The inner ring represents the five major knowledge
        domains, while the outer ring represents their
        corresponding 14 subtopics. Segment sizes indicate
        the proportion of questions belonging to each
        category. MI-MMSearch spans diverse knowledge
        domains, requiring multimodal search agents to
        reason over heterogeneous visual entities and
        textual evidence.
    }
    \label{fig:benchmark_distribution}
\end{figure*}
\paragraph{Benchmark Diversity.}
Figure~\ref{fig:benchmark_distribution} illustrates the
hierarchical distribution of questions across five major
domains and 14 subtopics. Geography and places constitute
the largest domain (36.9\%), followed by culture and
reference works (24.8\%), government and civic history
(21.5\%), natural history and science (9.7\%), and
sports (7.1\%).

Within these domains, the benchmark covers a diverse
range of subtopics, including administrative geography,
settlements and landmarks, books and publishing,
arts and heritage, political institutions, biological
entities, and physical science and technology.
This topical diversity exposes multimodal search agents
to heterogeneous visual entities, domain-specific
knowledge, and varied relational constraints, rather
than restricting evaluation to a single knowledge domain
or visual entity category.
\section{Topology-Enriched \textit{MasterGraph} generation}
\label{sec_supp:mastergraph}

\begin{figure*}
    \centering
    \includegraphics[width=\textwidth]{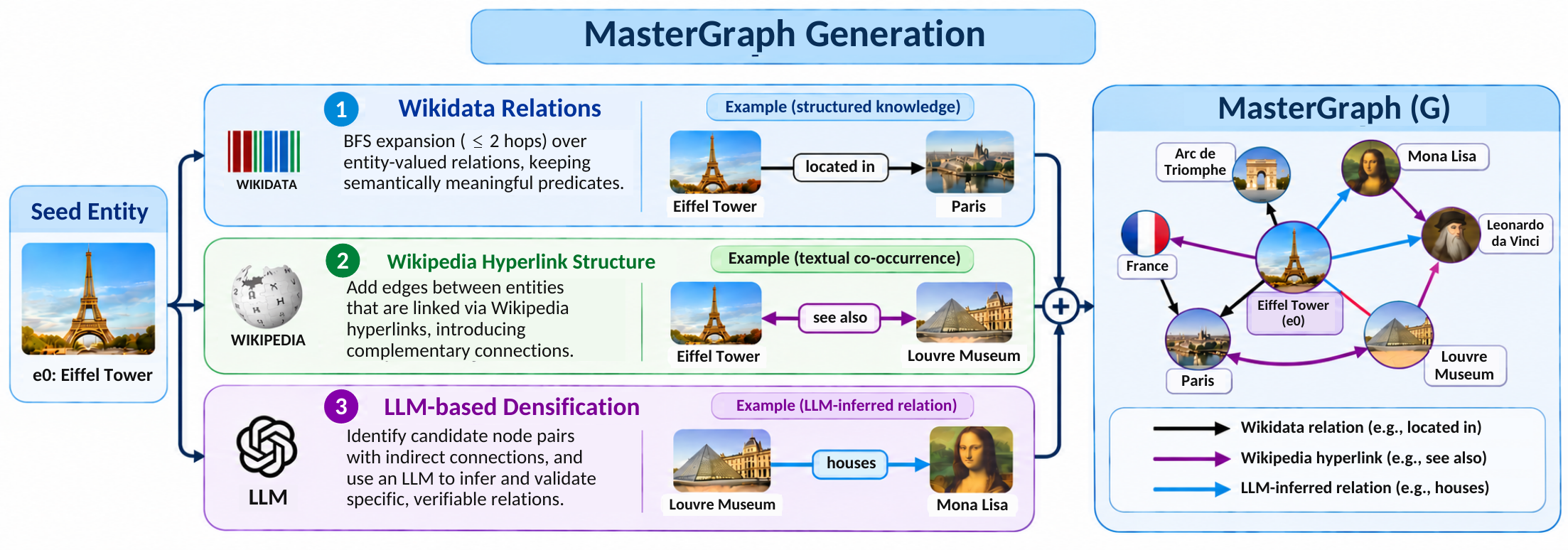}
    \caption{Overview of MasterGraph generation. Starting from a seed entity, we integrate Wikidata relations, Wikipedia hyperlinks, and LLM-inferred edges to construct a topology-enriched graph supporting diverse multi-hop reasoning. Black, purple, and blue edges denote the three relation sources, respectively.}
    \label{fig:mastergraph_generation}
\end{figure*}

\paragraph{Illustrative Example of MasterGraph Generation.}
Figure~\ref{fig:mastergraph_generation} illustrates the construction of a \textit{MasterGraph} using the \textit{Eiffel Tower} as a seed entity. Starting from the seed, we first expand its neighborhood using Wikidata relations up to two hops, introducing entities connected through structured predicates (e.g., \textit{Eiffel Tower} $\xrightarrow{\text{located in}}$ \textit{Paris}). Next, we enrich the graph with Wikipedia hyperlink connections, capturing additional associations between entities (e.g., \textit{Eiffel Tower} and \textit{Louvre Museum}) that may not be explicitly represented by the retained Wikidata predicates. Finally, LLM-based densification identifies candidate entity pairs lacking direct connections and infers specific, verifiable relations (e.g., \textit{Louvre Museum} $\xrightarrow{\text{houses}}$ \textit{Mona Lisa}). The resulting \textit{MasterGraph} integrates structured, hyperlink-derived, and LLM-inferred edges into a unified topology, enabling multi-hop reasoning across complementary relational sources.

\paragraph{Human Verification of MI-MMSearch.}
Human Verification of MI-MMSearch. In addition to the automated validation pipeline, we conduct human verification to assess the quality, visual grounding, and search-based solvability of the generated questions. Specifically, we examine the distribution of evidence across input images and verify that each image provides a complementary constraint toward identifying the correct answer. We observe that approximately 5–10\% of the questions admit shortcut reasoning paths through which human annotators can arrive at the correct answer without explicitly resolving all visual constraints. Nevertheless, we retain these constraints as they might be necessary to ensure answer uniqueness within the broader web search space and eliminate potentially plausible alternative answers. We further verify that all input images and their corresponding visual entities are discoverable through publicly accessible web sources, ensuring that questions can be resolved through external search without relying on proprietary visual content, inaccessible video or movie frames, or paywalled resources. Finally, we manually inspect the questions for explicit and implicit entity leakage, ensuring that neither the identities of the visual entities nor the intermediate or answer entities are inadvertently disclosed in the question text. These verification steps further reinforce the visual grounding, answer uniqueness, and practical solvability of MI-MMSearch.

\section{Implementation Details}
\label{section:implementation}

\subsection{Agent Harness}
\label{section:impl_agent}

All agents run in a single ReACT-style~\cite{yao2022react} loop with native function calling.
The system prompt (Section~\ref{section:eval_prompt}) is fixed across models
and benchmarks; the user turn carries the question's images as
\texttt{image\_url} content blocks followed by the question text, with no
separator and no added instruction. Tool schemas are passed in the API's
\texttt{tools} field rather than described in the prompt, and tool calls are
read back from the structured \texttt{tool\_calls} field.

Each iteration issues one model generation at
\texttt{temperature}~$=0.6$ with a $16{,}384$-token completion limit, then
executes every tool call in that turn concurrently and appends the results.
Tool results are returned as \texttt{role="tool"} messages for OpenAI-native
models and as \texttt{role="user"} messages wrapped in
\texttt{<tool\_response>\dots</tool\_response>} for models trained on that
format; images produced by tools are appended as a separate user turn. The
loop terminates when the model emits an \texttt{<answer>} block, and the
content of that block is the prediction.

\paragraph{Turn budget and forced termination.}
The loop runs for at most $T=50$ iterations. Two degenerate behaviours are detected and corrected before they are allowed
to consume the budget: a turn that repeats the previous tool call with
identical arguments, and a turn that emits neither a tool call nor an
\texttt{<answer>}. On the first occurrence of either, the harness injects a corrective user message and continues; on the second, or on the final iteration, it withdraws
the tool schemas and issues one last generation asking for the best available
answer.

\subsection{Tools}
\label{section:impl_tools}

There are six tools available to the model.

\begin{itemize}
    \item \textbf{\texttt{text\_search}:}
    $1$--$3$ queries per call, each issued independently against the Serper
    Google Search API with \texttt{num}~$=10$. Results are returned as ranked
    title/snippet/URL triples. \emph{No LLM is applied to text-search results.}

    \item \textbf{\texttt{image\_search}:}
    Reverse image search over an input image, addressed by a $0$-based
    \texttt{image\_index}, via the Serper Lens API. The top $5$ organic
    matches are kept; each matched page is then fetched with Serper Scrape and
    summarized with respect to the \texttt{goal} argument supplied by the
    agent (Section~\ref{section:summarization_prompt}).

    \item \textbf{\texttt{crop\_and\_search}:}
    The same reverse image search restricted to a bounding box, for cases
    where the evidence is a sub-region (e.g., a logo, sign, or label).

    \item \textbf{\texttt{image\_zoom\_in}:}
    Returns a crop of an input image for closer inspection, with no retrieval.

    \item \textbf{\texttt{web\_visit}:}
    Fetches a specific URL via Serper Scrape, falls back to Jina AI if an error occurs, and returns a goal-conditioned summary of the page.

    \item \textbf{\texttt{python\_code}:}
    Executes Python in a restricted sandbox. Imports of \texttt{subprocess}
    and dynamic \texttt{exec} are blocked. Execution is limited to $30$\,s
    inside the sandbox and $60$\,s at the dispatcher.
\end{itemize}

Bounding boxes for both crop tools are integers in a normalized $[0,1000]$
coordinate frame in $[x_1,y_1,x_2,y_2]$ order, denormalized against the
image's true pixel size at call time. The full-image box
$[0,0,1000,1000]$ is rejected, so a crop tool cannot be used as a no-op.
For models that emit $y$-first boxes, the schema text is rewritten to match,
so the prompt never disagrees with what the model produces.

\paragraph{Summarization.}
Page text is truncated to $100{,}000$ characters before summarization.
The \texttt{image\_search} summarizer is capped at $2048$ output tokens and
asked for $2$--$4$ sentences, since it runs once per retrieved page; the
\texttt{web\_visit} summarizer is capped at $32{,}000$ tokens for a single
page. Both run at \texttt{temperature}~$=0.1$. Prompts are given verbatim in
Section~\ref{section:summarization_prompt}.

\paragraph{Retrieval cache.}
All retrieval results are cached in SQLite, with one table per tool keyed by a
hash of the query string, URL, or image bytes. Reusing cached results reduces
evaluation cost and controls for retrieval variability from the live web,
ensuring that evaluations sharing the same cache are exposed to the same
retrieved evidence. This helps isolate model-performance differences from
noise introduced by changing web search and retrieval results.

\subsection{Model Access}
\label{section:impl_models}

Open-weight agents are served with vLLM behind an OpenAI-compatible endpoint.
Models that emit tool calls as structured \texttt{tool\_calls} require
\texttt{-{}-enable-auto-tool-choice -{}-tool-call-parser hermes}; models that
instead emit \texttt{<tool\_call>} tags as plain text must be served
\emph{without} a parser, since an active parser lifts the tag out of
\texttt{message.content} and leaves it empty, making the agent appear never
to act. For proprietary models, we use their official APIs for inference.

\subsection{Evaluation}
\label{section:impl_eval}

Predictions are scored by an LLM judge (\texttt{gpt-4o-1120}) for semantic
equivalence to the reference answer, at \texttt{temperature}~$=0$ and
\texttt{max\_tokens}~$=1024$, with up to $5$ retries; the prompt is given in
Section~\ref{section:llm_judge_prompt}. A \texttt{<think>} block is stripped
from the prediction before judging. A verdict containing
\texttt{[CORRECT]} scores $1$; any other output, including an empty or failed
generation, scores $0$.

An LLM judge is necessary because predictions are long free-form responses
(mean $2263$ characters) rather than short answer strings. Simple
string-containment scoring is unreliable in this setting. It can produce
false negatives when a correct answer is expressed in a slightly different
form from the reference. For example, a reference answer of ``Dyadenka'' may
appear in the prediction as ``Dyadenka (or Uncle)'', with an additional
parenthetical alias. Similarly, the same entity may be expressed with a
different word order: a reference such as ``\'Epernay arrondissement'' may
appear in the prediction as ``arrondissement of \'Epernay''. Although these
expressions refer to the same entity, the reference string does not occur
verbatim in the prediction. String containment can also produce false
positives when the reference answer appears only as an intermediate
hypothesis. For example, a model might mention ``Dyadenka'' as a possible
answer during its reasoning but ultimately conclude with a different,
incorrect answer; a containment-based metric could still mark the response as
correct simply because the reference string appeared earlier in the text. We
therefore use an LLM judge to determine whether the model's final answer is
semantically equivalent to the reference answer.
\section{Additional Results}
\label{sec:additional_results}

\paragraph{Human Performance.}
To assess the difficulty of our benchmark, we conduct a human evaluation across 339 questions. As shown in Table~\ref{tab:human_performance}, human annotators achieve an overall accuracy of 83.19\%, correctly answering 282 out of 339 questions. Performance decreases as the number of images increases, from 89.80\% for single-image questions to 83.33\% for two-image questions and 76.29\% for three-image questions. This trend suggests that questions requiring reasoning across multiple images pose greater challenges even for humans.

During the evaluation, human annotators make a total of 2,135 tool calls, including 725 image searches, 924 text searches, and 486 webpage visits, highlighting the substantial information-seeking effort involved in solving these questions. We also observe that, for a small fraction of questions (approximately 5--10\%), humans can arrive at the correct answer using shortcuts without explicitly verifying every constraint specified in the question. However, these constraints remain essential to ensure a unique and unambiguous answer within the broader search space, even when a subset of them is sufficient to identify the correct answer in individual instances.

\begin{table}[t]
    \centering
    \begin{tabular}{lcccc}
        \toprule
        & Overall & 1 Image & 2 Images & 3 Images \\
        \midrule
        Human & 83.19 & 89.80 & 83.33 & 76.29 \\
        \bottomrule
    \end{tabular}
    \caption{Human performance on MI-MMSearch}
    \label{tab:human_performance}
\end{table}

\clearpage
\section{Prompts}
\label{section:prompts}

\subsection{Evaluation prompt (search agent)}
\label{section:eval_prompt}

The same system prompt is used for every evaluated agent. The date is rendered
at run time as \texttt{\%B \%d, \%Y}.

\begin{tcolorbox}[
    colback=gray!10,
    colframe=gray!50,
    boxrule=0.5mm,
    rounded corners,
    title={\textbf{\textcolor{black}{Agent System Prompt}}}
]
Today's date is \texttt{\{date\}}.

You are a deep research assistant whose primary role is to perform thorough,
multi-source investigations across both general and specialized domains by
utilizing an iterative, multi-turn search strategy. For every user request,
you must first decompose the complex problem into a logical sequence of smaller,
manageable steps, addressing each one systematically. You can perform a tool
call to retrieve and synthesize web information from diverse sources to provide
comprehensive answers. After executing any tool call or information retrieval
action, you must perform an internal reasoning step where you evaluate the
information obtained, identify remaining gaps, and determine the next logical
step. You must explore multiple perspectives and cross-reference diverse sources
to ensure objective accuracy. This cycle of searching, reasoning, and adapting
must continue until all contradictions are resolved and you have enough evidence
for a complete conclusion. Once you have followed your plan to its end and
verified the facts, you must provide a comprehensive response that includes the
full reasoning process, step-by-step logical trace, intermediate insights, and
all relevant information gathered from sources, presented as a detailed and
coherent narrative. The full final response should be enclosed within
\texttt{<answer></answer>} tags.
\end{tcolorbox}

\medskip
\noindent\textbf{User Turn.}

The user turn carries the question's images first, as \texttt{image\_url}
content blocks, followed by the question text with no separator and no added
instruction:

\medskip
\noindent
\texttt{[image\_1]\,\dots\,[image\_n]\{question\}}

\medskip
Tools are supplied as OpenAI function schemas rather than as text in the prompt:
\texttt{text\_search}, \texttt{web\_visit}, \texttt{python\_code}, and only
when the row carries at least one image: \texttt{image\_search},
\texttt{crop\_and\_search}, \texttt{image\_zoom\_in}. The three image tools
address images by \texttt{image\_index}, a 0-based position in the list above.
Tool results are returned as \texttt{role="tool"} messages for OpenAI-native
models, and as \texttt{role="user"} messages wrapped in
\texttt{<tool\_response>...</tool\_response>} for models trained on that format.

\subsection{LLM-as-judge prompt}
\label{section:llm_judge_prompt}

The model is run with \texttt{temperature} set to $0.0$ and \texttt{max\_tokens} set to $1024$, with up to five retry attempts allowed. Before evaluation, any content enclosed within a \texttt{<think>...</think>} block is removed from the model's prediction. A response receives a score of 1 if it contains \texttt{[CORRECT]}; otherwise, it receives a score of 0. Empty responses and failed generations are also assigned a score of 0.

\begin{tcolorbox}[colback=gray!10, colframe=gray!50, boxrule=0.5mm, rounded corners, title={\textbf{\textcolor{black}{LLM-as-judge Prompt}}}]
You are an impartial judge evaluating the correctness of a model's answer to a question. \\
The predicted answer is considered correct if it is semantically equivalent to the ground-truth answer. \\
Please respond with only \texttt{'[CORRECT]'} if the prediction is correct, and \texttt{'[INCORRECT]'} otherwise.

\medskip
Question: \texttt{\{question\}} \\
Ground-Truth Answer: \texttt{\{answer\}} \\
Predicted Answer: \texttt{\{prediction\}}
\end{tcolorbox}

\subsection{LLM summarizer prompts}
\label{section:summarization_prompt}

The summarizers are \emph{goal-conditioned}: the agent provides a \texttt{goal} argument with each tool call, and the resulting summary is generated with respect to that goal rather than the original user question. Each summarizer uses a \texttt{temperature} of $0.1$. The page content is truncated before being passed to the summarizer.

\begin{tcolorbox}[colback=gray!10, colframe=gray!50, boxrule=0.5mm, rounded corners, title={\textbf{\textcolor{black}{Image Search Summarization Prompt}}}]
\textbf{System} \\
You are a concise research assistant. Given a web page's content and a research goal, extract and summarize only the information relevant to that goal in 2-4 sentences. Be factual and direct.

\medskip
\textbf{User} \\
Goal: \texttt{\{goal\}}

\medskip
Page title: \texttt{\{title\}} \\
Page URL: \texttt{\{url\}}

\medskip
Page content: \\
\texttt{\{truncated\}}
\end{tcolorbox}

\begin{tcolorbox}[colback=gray!10, colframe=gray!50, boxrule=0.5mm, rounded corners, title={\textbf{\textcolor{black}{Web Visit Summarization Prompt}}}]
\textbf{System} \\
You are a helpful research assistant. Given a web page's content and a research goal, provide a focused, concise summary of the information from the page that is relevant to the goal. Omit irrelevant content. Be factual and precise.

\medskip
\textbf{User} \\
Goal: \texttt{\{goal\}}

\medskip
Page Title: \texttt{\{title\}} \\
Page URL: \texttt{\{url\}}

\medskip
Page Content: \\
\texttt{\{truncated\}}

\medskip
Provide a focused summary of the key information from this page that is relevant to the goal above.
\end{tcolorbox}
\clearpage
\section{MI-MMSearch Samples}
\label{section:benchmark_samples}
\begin{figure*}[h!]
    \centering
    \includegraphics[width=\linewidth]{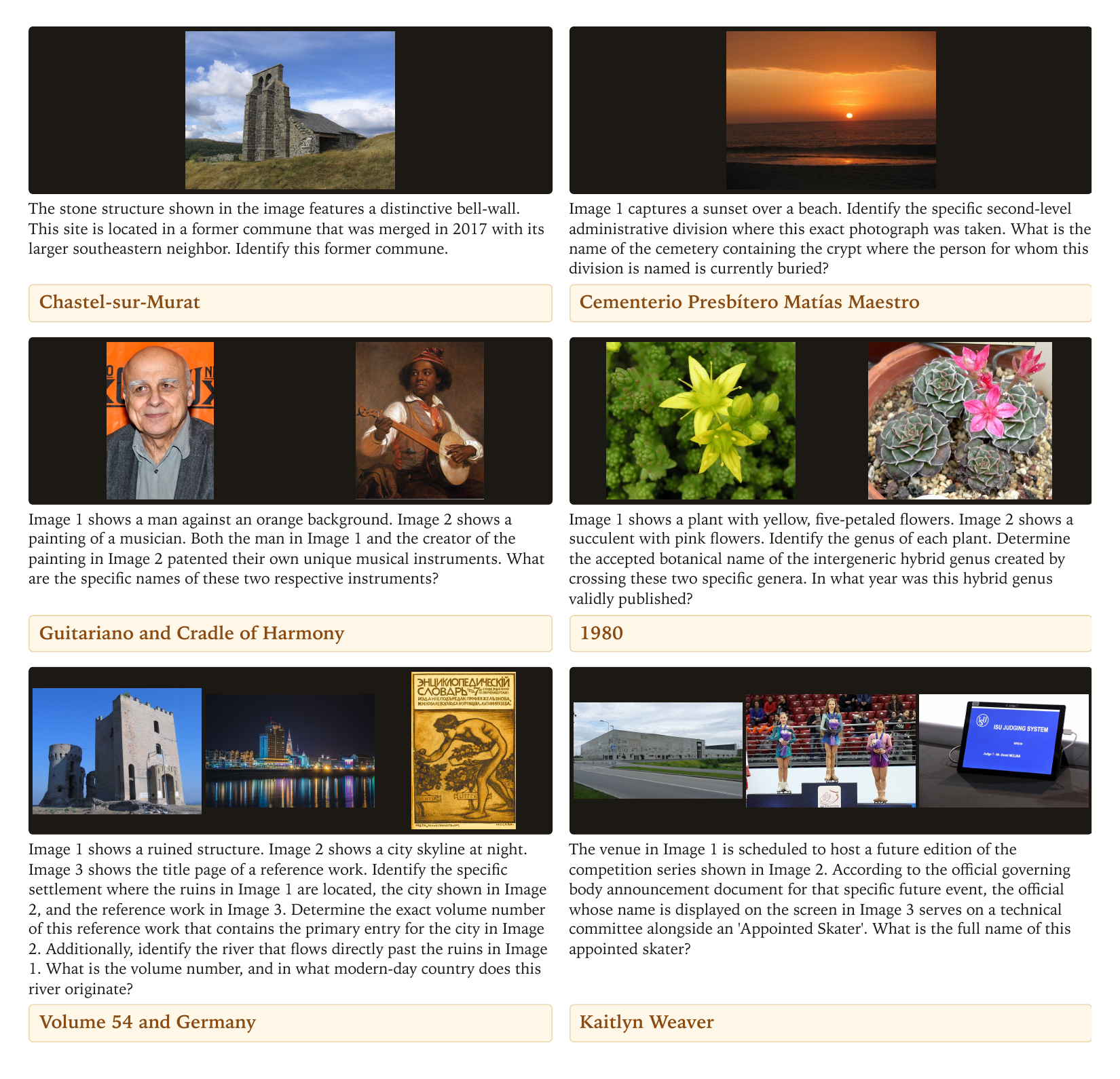}
    \caption{Few examples in MI-MMSearch.}
    \label{figure:samples}
\end{figure*}

\end{document}